# Agentic Neurosymbolic AI in Industry: A NeSyOps Methodology for Safe AI Deployment

**Luís C. Lamb**
AI Innovation Institute, Stony Brook University, NY, 11794, USA
luislamb@acm.org[i]

**Abstract**

Neurosymbolic AI brings together sound formal reasoning and fast neural-based machine learning to provide a methodology for AI design, development and deployment. Key advantages of this methodology are the principled design and formal verification of AI systems that can be safely deployed in industry. Large Language Model-based agent models have made AI systems potentially deployable at an unprecedented scale in industry. This raises significant challenges for those who design, develop and, more importantly, deploy AI and Machine Learning systems and technologies in safety-critical domains. In this paper, I argue that neurosymbolic AI is a natural architecture for agentic AI systems that combines LLM agility and flexibility with provable guarantees offered by symbolic formal methods like automated reasoning. I illustrate the argument by a staged software engineering-grounded workflow (NeSyOps) and two examples: an airline refund policy and Dijkstra's Dining Philosophers problem. This shows how neurosymbolic verification helps align agentic AI systems with requirements, regulations, and industry standards and demands.

## 1. Introduction

The deployment of AI in industry has become a reality with several corporate use cases and products announced [1,2,3]. LLM-based code support has led to the rise of agentic AI systems that can now plan, call working and off-the-shelf office tools (emails, spreadsheets, databases), provide "advice" to users and, more importantly, can act autonomously on a user's or organization's behalf. Critically, these capabilities are now in the hands of both experienced developers and novice AI practitioners and managers, who had never written professional software, used AI or built anything like a complex multiagent system before the arrival of vibe coding and the proliferation of agentic AI.

This widespread deployment of AI in small, medium, and large enterprises has far outpaced these multiagent systems’ capacity to offer any kind of guarantee regarding their own behavior. Agents that plan multi-step tasks, invoke external tools, and modify their own state, or that of the system they act upon, including external data sources, can cause undesired behaviors and increase operational, financial, and reputational organizational risks. Indeed, the agents' underlying programs are not fixed code, but a probability distribution over token sequences, from which actions are sampled at each step. As internet pioneer Vinton Cerf has recently argued, *"we will need more than alignment to discipline the behavior of the artificial actors we have created"* [4].

This marks a significant departure from how software has been developed since the von Neumann architecture was proposed in the 1940s. Software used to be deterministic and interpretable (mostly). Now, it seems that under this paradigm, agentic AI software has become a probabilistic construction whose behavior may be difficult, or impossible, to fully interpret. This (paradigmatic) shift in software engineering introduces a risk model for software and AI deployment that researchers do not fully understand yet. Moreover, it significantly increases business risks as AI is deployed across economic sectors.

However, some research communities have been building a solution to tackle exactly these problems

[i] A version of this paper will appear in the AI Magazine, a AAAI Publication.

for years, from different perspectives and methodologies:

(i) the Neurosymbolic AI community [5,6], which since the 1990s has researched principled ways to combine the fast-learning capacity of neural networks with the verifiable, sound representational and inference guarantees of symbolic logic via knowledge representation, reasoning about time, knowledge, and uncertainty, and theorem-proving [7, 8, 9];

(ii) the formal verification community, which has developed proof assistants (Coq, Isabelle, Lean) and automated reasoning tools like SAT and SMT solvers, now being deployed in industry [1, 10].

In this paper, I will argue that agentic AI in the LLM (or GenAI) era is the point in time when **these two lines of research must converge**. To contribute to this effort, I suggest a practical framework and workflow, grounded in both the software engineering and neurosymbolic AI methodologies.

## 2. Agentic AI Systems: From and to Neurosymbolic Cognitive Agents

Research on the integration of learning and reasoning in AI predates the Agentic LLM era.[2] In fact, this integration is the motivation of neurosymbolic AI from the early days. In neurosymbolic AI research, already in the early 2000s, researchers used prototypical multiagent scenarios [8, 9], widely studied in multiagent AI at that time [11], as testbeds for their integrated learning and reasoning models.

The dominant foundational approach to multiagent AI was originally developed based upon the computational BDI (belief-desire-intention)[3] model of Rao and Georgeff [12], which was in turn inspired by Bratman's philosophical analysis of agentic behavior [13].[4]

Later, one of the first contributions to the design of agents that learn **and** reason simultaneously was the Neural-Symbolic Cognitive Agent (NSCA), introduced in [16]. In this work, a connectionist temporal logic developed in [8, 17] is combined with Restricted Boltzmann Machines building an agent capable of learning complex temporal relations online under environmental uncertainty, reasoning probabilistically about the knowledge learned, and representing that knowledge in a logical format for validation in a training simulator. Further, this model was shown effective in $CO_2$ emissions control [18].

Today, however, one paradigm under which agentic, LLM-based AI can be developed is the so-called ReAct framework [19]. In ReAct, the authors state that their "*paradigm combines reasoning and acting with language models for solving diverse language reasoning and decision-making tasks"* and that ReAct is intuitive, easy to design, flexible, general, performant, robust, human-aligned and controllable [19]. ReAct has been evaluated on domain tasks such as question-answering, fact verification, and interactive decision-making benchmarks.

However, Verma, Bhambri, and Kambhampati [20] analyzed the planning and reasoning abilities of LLMs under the ReAct prompting framework. In [20], they pointed out the need for critically examining "prompt-engineering methods which claim emergent abilities of LLMs."

They show that interleaving reasoning with action does not seem to matter; i.e., systematic variations to the input prompt showed that performance is minimally influenced by interleaving reasoning trace with action execution, or the content of the generated reasoning traces. It means that the *"LLMs performance is neither due to interleaving reasoning traces and guidance information generation with action execution, nor due to the specific nature of the guidance information."*

[2] See references [5-9] for a deeper understanding of how learning and reasoning have been developed in AI.

[3] In a very succinct way, an agent under the architectural BDI framework is endowed with certain "mental attitudes [13]" of belief, desire, and intention. Under this interpretation of multiagent systems, Rao and Georgeff define that beliefs represent the information an agent has about its state, desires define the motivation of agents to achieve a goal associated with the state, and intentions define the deliberative state of an agent. These BDI attitudes determine the multiagent system behavior (expressed rationally) to achieve efficiently or optimally, the specified goals often in a distributed scenario [14].

[4] Also in the 1990s, the interactive behavior within distributed multiagent systems (especially regarding reasoning about knowledge and problem-solving via formalized logics) was rigorously axiomatized, notably by Fagin, Halpern, Moses and Vardi [11]. In addition, methodologies for the design of multiagent systems [14, 15] and in fact, the pedagogical practice of AI involved agent systems. On the cover of AI's standard textbook since the 1990s (see [15]), one can read "The Intelligent Agent Book."

Further, they show that the perceived reasoning capacity of LLMs is a result of *"exemplar-query similarity and approximate retrieval,"* not any inherent reasoning ability. In other words, the LLM does well when the task is like few shot examples it was given, and it does not do as well when it does not. As a broader impact, [20] highlights the need to *"improve experimentation standards for the agentic LLM community."* This research shows that agents developed under methodologies still under research must be carefully verified. They may work in certain research experiments but, unfortunately, may not be robust enough for production environments and deployment under strict AI governance principles in large corporations, especially in safety-critical domains like finance, healthcare, energy, defense, aerospace, drug discovery, and utilities management in general [21].

In a nutshell, developments in agentic AI software show that agent-driven systems developed under the current (unstable, non-standardized) methodologies, which are still mostly in the research stage (though at a fast, accelerated pace due to fierce competition among AI companies) are unfortunately not robust enough for software production environments.

## 3. Neurosymbolic Methods in Agentic AI Design, Development and Deployment: Towards NeSyOps

So far, even established methodologies like DevOps, MLOps, and LLMOps [21, 22] have not fully incorporated solid principles that assure that AI-based (more precisely, agent-based) software engineering will deliver production-level, stable and robust code bases and products.[5] These gaps lead in practice to *technical debt*. In agent-based systems, rules are often enforced only by prompts, with no separate artifact (e.g., a rule file a solver can check them against before some violation happens). In the current methodological practice, verification (or testing) is carried out at the CI (continuous integration) stage as a certification or assurance step before CD (continuous deployment). It mostly happens as unit and integration tests and security scanning in the case of DevSecOps. These are run on every code commit, and failures block the pipeline.

In MLOps [22], the verification step happens alongside the model lifecycle. It starts in pre-training (when data is validated), it continues in post-training (before deployment or production via offline evaluation, behavioral tests, fairness and bias audits), during deployment (e.g., by canary releases to compare outputs before full rollout), and also post-deployment (e.g., by continuous monitoring of model drift, performance decay, hallucination rates, etc.)

Notice, however, that neither testing in DevOps, nor offline evaluations in MLOps / LLMOps are a *formal verification*. Current validation practices provide some confidence over a limited number of test cases, not a formal proof encompassing the full input space. This is exactly where neurosymbolic AI approaches are in-vited into the pipeline. They will not replace consolidated XOps industrial practices. Neurosymbolic AI will provide the missing assurances via a verifiable inference layer that fills the gap between the probabilistic estimate a well-tested (agentic) AI system offers and what a system proven to conform to its specification will guarantee.

[5] DevOps, DevSecOps, DataOps, MLOps, LLMOps are used in industry to manage the (AI) software operations stack in production. AgentOps is the newcomer focused on governing and monitoring agents. I will not cover them in depth. Basically, these terms describe how the modern software development discipline evolved over the last decades across several frameworks. Understanding which is the best operational methodology for a business demands deep expertise in building, deploying, and maintaining data, models and agentic systems. DevOps and (the security-focused) DevSecOps automate the software process: build, test, deploy, maintain, repeat. The focus is on speed, reliability, and agile-based methods enforcing team collaboration and accountability. Dev + Ops suggest that development and operations are combined into a continuous and collaborative pipeline rather than two separate processes running under two separate teams. AIOps is frequently mentioned alongside the other XOps but it refers to the use of AI and ML for IT operations, e.g., to automate IT infrastructure management, incident response, anomaly detection, optimizing system performance and so on. Advances and the explosion of interest in secure, data-driven, then ML-driven software and AI usage led to the other methodologies (DevSecOps, DataOps, MLOps, LLMOps, and AgentOps). See refs. [21, 22]

In this context of accelerated and unstable agent-driven software development, Kahneman's distinction between System 1 (fast, intuitive reasoning) and System 2 (slower, reflective reasoning) [23] offers a useful, if still informal, lens on this scene, as follows. Verma, Bhambri, and Kambhampati's results suggest that ReAct-like agents operate largely like the System 1 "cognitive" mechanisms that work by fast exemplar-query similarity and retrieval, even when their outputs are presented as deliberate reasoning trace, which [20] shows to be inaccurate.

The analogy with Kahneman’s ideas should not be read as a scheme in which System 1 makes an error, then System 2 corrects it. In Kahneman's research, System 1 works well most of the time. It is fast, effortless, and usually right in familiar contexts. System 2 is slow, deliberative, effortful and, as Kahneman himself puts it, "lazy." System 2 is called on selectively, when System 1 meets something surprising or when the cost of an error is high [23]. This division of labor is exactly what inspires the methodology proposed here. Running a symbolic solver on every agent output would be costly, akin to deliberating over every single decision. What is needed in AI is a principled way to decide when the costly System 2 check is worth running. In the NeSyOps workflow described in Section 4, Stage 1 (Risk classification) is where this decision is made, using existing risk frameworks: low-risk and reversible actions proceed on the agent's fast System 1 judgment, while severe or irreversible ones are routed to formal verification steps. A fully principled account of this trade-off remains open (See Section 4.2).

Neurosymbolic AI's core motivation is combining fast, learned neural pattern recognition (System 1) with a reflective, verifiable logical inference (System 2). It can be seen as the alternative methodological proposal that couples System 1 and System 2 processes needed to provide assurances to agent-driven software development. This coupling is the missing safeguard for the agentic technologies' System 1 outputs that impact the real-world through their actions and fast decisions. System 2 will then constrain, verify, or validate such outputs before deployment.

Companies are now beginning to realize this in practice: Neurosymbolic AI, whose combination of learning and reasoning parallels Kahneman's human cognitive reasoning findings, is not only a theoretical research endeavor, but a practical engineering methodology. Neurosymbolic AI fills the methodological gap existing between the fast approximations or classifications provided by deep learning (or agent-based) technologies and the increasingly effective, logic-based methods (that result in sound reasoning-based AI outputs, decisions, or judgments).[6]

Recently, neurosymbolic AI researchers proposed the RAIL (Reasoning, Assurances, Interfacing, and Learning) principles for neurosymbolic AI design and development [24]. RAIL was positioned as a synthesis of the field. First, it identifies that decades of applied neurosymbolic research like the NSCA agents [16], connectionist temporal, intuitionistic and modal logics [8, 9], DeepProbLog [25] and Logic tensor networks [26] can be synthesized alongside more recent work like AWS's automated reasoning checks (ARc)[1].[7]

The RAIL authors also identify that a number of existing AI systems, such as DeepMind's Alpha-* family and tool-augmented LLMs are, in fact, neurosymbolic systems [24]. RAIL is a useful methodology because it provides clear dimensions to position and start the design of agentic AI systems under a neurosymbolic perspective. For instance, ReAct agents mentioned above are implicitly at the weak end of RAIL's reasoning and assurances dimensions, given the results of [20]. More clearly, reasoning in ReAct is based on pattern matching and assurances are not formally verified.

[6] Here the author has used reasoning and logic in ways that may seem somewhat *too informal* to the formal methods researcher or theoretical computer scientist. I am trying to communicate with a reader who might have not studied (computational) logic. Some of these readers *believe* that LLM outputs are a result of a reasoning (sic) process. I claim that they are not. Under a formal computational viewpoint, reasoning must be *proved* sound. There is no proof, in the current literature, that LLMs reason soundly in the formal logic and computational interpretation of the term.

[7] ARc is now a public service offered by AWS that *"uses LLMs with human guidance to formalize natural language policies"* and *"inference-time autoformalization"* to validate the logical correctness of the statements expressed in natural language against such policies [1].

AlphaGeometry [27] produces its proofs in explicit symbolic form. Thus, it supports explicit formal reasoning about the outputs of the system, being placed at the strong end of the reasoning dimension. As the RAIL authors put it *"by using structured representations, these systems [AlphaProof, AlphaGeometry] offer strong assurances by design,"* [24] as opposed to ReAct agents. As explained in [24] neuro-guided search systems (the Alpha* family) have high interfacing from user to system: the user can provide new lemmas to AlphaProof and AlphaGeometry [27, 28], and the system will remain operational. However, the interfacing from system to user is limited because the decisions of the system take place within the black box neural network. AlphaProof does not explain why it proposes a specific lemma to be considered in building the interactive proof [24, 28].

As regards the Learning dimension of RAIL, in most neuro-guided search systems like AlphaProof, learning is knowledge-guided. The neural component learns how to make decisions constrained by structured representations. (see [24] for detailed explanations).

## 4. Adding Neurosymbolic Stages to AgentOps

I propose an extension called NeSyOps (Neurosymbolic Operations). It denotes the addition of a formal verification stage, operating over an explicit rule base held separately from the agent, to existing AgentOps, LLMOps, and MLOps pipelines. To fill the methodological gap in which models or agents' validation is run via testing with no formal guarantees when developing Agentic AI systems, next I synthesize how to add the neurosymbolic methodology into AgentOps/XOps pipelines [29]. The workflow proposed here is compatible with the VeriGuard approach, recently proposed by Google researchers [30] who develop a methodology to provide safety guarantees for agentic AI using a *"dual-stage architecture designed for robust and verifiable correctness"* which is closely aligned with the proposal made here and the RAIL principles. Here I focus on a simplified AgentOps methodology, showing how the neurosymbolic methods are integrated with such development frameworks [24, 29, 30].

These improvements over AgentOps will not require replacing existing AgentOps or XOps pipelines to adapt to the neurosymbolic methodology. My objective is to show that AgentOps (or LLMOps/MLOps) can be improved and benefit from adding a neurosymbolic layer. Cloud providers are already adopting this kind of process [1].[8] It requires one new verification stage, supported by two preparatory steps that extend existing specification and testing practice. Concretely, of the six stages in Fig. 1, Stage 5 (Verify) is new. Stage 2 (Encode rules) and Stage 4 (Formalize actions and properties) are new preparatory steps built on existing specification practice. Stages 1 (Classify risk), 3 (Scope the model), and 6 (Deploy and monitor) are existing AgentOps/MLOps practice, reused here with one change: cases that Stage 6 finds uncovered are fed back into the rule file of Stage 2.

In Fig. 1, a simplified six-stage neurosymbolic development workflow is presented. Stages 1 to 4 build on existing AgentOps practice[9] [29]. Stages 2 and 4 extend it with formal specification. Stage 5 is the neurosymbolic step: a deductive, logic-based solver check, which existing XOps methodologies were not designed to provide in production environments. Stage 6 is typical of methodologies that self-refine, enforcing that runtime checks log both the natural language specifications and the formal proofs or counterexamples that are fed back into Stage 2, allowing for model evolution. Notice that this **figure only encompasses the neurosymbolic phase of the AgentOps workflow**. This workflow assumes that an agent's goal and scope have already been defined.

The six stages are:

(1) **Classify risk** by reversibility and severity of failure. This stage determines which actions need the formal verification that follows; in Kahneman's terms, it decides when System 2 is called upon. e.g., NIST AI Risk Management Framework, EU AI Act risk tiers[10]

(2) **Encode rules**. Write the domain constraints in a formal language (description logics, OWL, TLA+,

[8] For instance, Google's Agent Development Kit organizes the agent's lifecycle around build, evaluate and deploy phases, into which a neurosymbolic verification stage can be inserted. https://developers.googleblog.com/en/agent-development-kit-easy-to-build-multi-agent-applications/

[9] Can also be adapted to MLOps or LLMOps, depending on the use of methodology.

[10] Risks can be classified using, e.g., NIST AI RMF risk categories, DO-178C criticality levels and EU AI Act Risk Tiers.

Datalog, etc.). For instance, refunds are never bigger than the original purchase price.

(3) **Scope the model**. Limit the model to what it is allowed to do autonomously. The Agents/LLM can suggest actions, but for risky actions, it does not have the decision power. e.g., JSON Schema, NeMo guardrails, Open Policy Agent (OPA).

(4) **Formalize the actions and properties.** Translate the agent's (LLM-generated) natural language proposal, or the system property to be guaranteed, into a formal language. e.g., using SMT-lib, first-order logic, Lean, or Coq proof terms.

(5) **Verify** the action via a neurosymbolic method. A solver checks the formalized action or property against the rules. This symbolic check, applied to the neural agent's output, makes the pipeline neurosymbolic. Output is a proof or counterexample. e.g., model checker, Lean, Coq, Isabelle, Z3.

(6) **Deploy and Monitor**. Once verified, the agent action is allowed to happen. The system keeps monitoring every run. If a new situation/state arises that Stage 2 did not cover, this is flagged and the rules (model) are updated. e.g., Bedrock guardrails, Open Policy Agent (OPA) at runtime.

## 4.1 Examples of NeSyOps in AgentOps Scenarios

Consider the Airline refund policy under NeSyOps for the scenario described in AWS's ARc paper [1].

Problem Premises: an airline uses a chatbot that answers refund questions from customers. AWS built a real system ARc that checked exactly this kind of policy in their paper [1]. Here let us run through the six NeSyOps stages.

**Stage 1 Classify Risk:** A wrong eligibility answer creates legal exposure and causes trust issues at scale, given the size of the airline enterprise. Since this decision happens frequently and the cost of getting it wrong is real, it is worth building a formal verification for this case, instead of trusting an LLM-based chatbot to answer it correctly.

**Stage 2 Encode Rules.** A professional expresses the airline's refund policy as a set of rules into a formal language. A second professional reviews the rules. Imagine that the policy had logical gaps (which often happens), thus a human vets to resolve ambiguities the textual document left implicit. Say, some passenger dies on the day of the flight, and the policy did not cover this case.

**Stage 3 Scope the model.** The chatbot proposes an eligibility determination. It does not issue the refund; this remains human controlled.

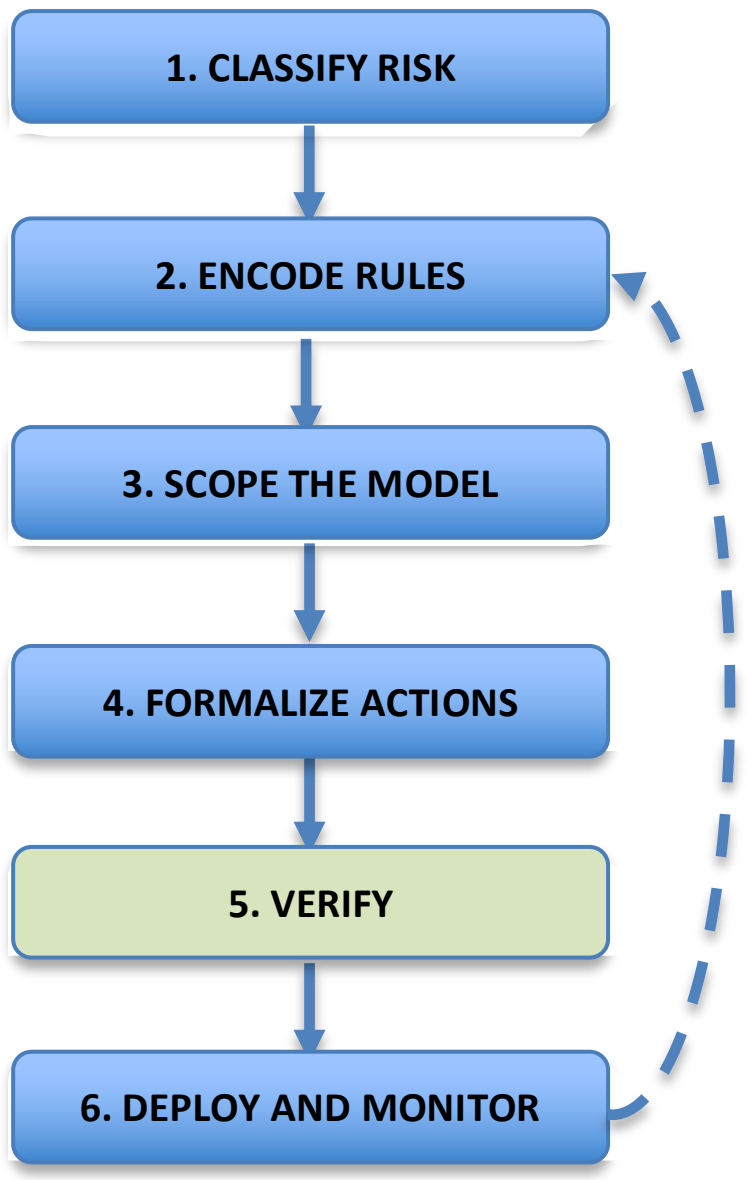

Figure 1: The six-stage NeSyOps workflow added to existing AgentOps/MLOps pipelines. Stages 1 to 4 prepare an agent's proposed action for checking. Stage 5 in beige is the core neurosymbolic step. In Stage 5 a solver checks the action against the encoded rules and returns a proof or counterexample. The dashed arrow shows the feedback loop. If Stage 6 finds a case the rules of Stage 2 did not cover, that case is added to the rule file in Stage 2, not fixed by rewriting a sentence in the agent's prompt, which is how this kind of gap (that leads to technical debt) is usually managed today.

**Stage 4 Formalize the actions.** A candidate answer is translated into a formal claim. A customer asks: "My flight operated but I did not travel because I was denied boarding. Am I eligible for a refund?" The chatbot replies: "Yes, if you were denied boarding you are eligible for a full refund." The chatbot answer is translated into a formal statement. For instance, the Premises here are: "flight operated and did not travel, and disruption reason is denied boarding"; therefore, the conclusion is "refund eligible."

**Stage 5 Verify.** A solver checks that formal statement against the rules of Stage 2. Rule 1: flight operated and did not travel, then not eligible. Rule 2: disruption reason is denied boarding, then eligible. Both rules are applicable here. Result: ARc returns an *Impossible* finding: the premises contradict the policy model, so the rule base must be repaired before any answer can be checked [1]. The solver does not guess which rule prevails; it flags the contradiction in the policy, not an error by the LLM/chatbot.

**Stage 6 Deploy and Monitor**. The contradiction is logged and sent to whoever owns the policy, so this person decides how to fix the rules. For instance, adding an exception, explicitly, for denied boarding. Applied across a whole policy, this process typically surfaces other gaps of this kind, each of which needs human oversight and decision.

The contradiction above reflects a policy inconsistency. A more common case is an agent error, which Stage 5 also catches. Suppose the policy owner has fixed the denied-boarding gap, and the rule base now includes a new Rule 3: if the passenger accepted a travel voucher for a cancelled flight, then the passenger is not eligible for a cash refund. A customer asks: "The airline cancelled my flight, and I took the voucher they offered. Can I still get my money back?" The chatbot replies: "Yes, cancelled flights are always eligible for a full refund." Stage 4 formalizes the answer as: flight cancelled and voucher accepted, therefore refund eligible. In Stage 5 the solver finds that this conclusion is not logically entailed by the rules; on the contrary, Rule 3 entails its negation. The solver returns the counterexample and the rule that the answer violates. The answer is blocked before it reaches the customer, and the agent is asked to regenerate it, or the case is escalated to a human. Here the policy is sound, and the error is the agent's: this is the routine function of Stage 5 in deployment.

The AWS paper [1] reports clear advantages of the neurosymbolic approach. In a case study on an airline refund policy, after human reviewers inspected and refined the automatically generated rules, soundness rose from 96.8% to 100% and recall from 25% to 45.5%.

Now, let us consider **another example**: **The Dining Philosophers problem**, originally proposed by Dijkstra as an exam question in 1965 and later reformulated by Hoare to analyze resource allocation and synchronization in distributed systems [31, 32]. The purpose of this example is of a different nature than the airline ticket policy above. While the airline case checks a single static claim against a fixed rule base, the Dining Philosophers problem concerns a temporal property that must hold across every possible interleaving of concurrent agents. In earlier work, my co-authors and I encoded each philosopher's policy as a temporal logic program, translated it into a recurrent neural network, and showed that agents given this symbolic background knowledge learned to synchronize faster and allocate shared resources more effectively than agents learning from data alone [17]. NeSyOps now adds the complementary step of formally verifying that such a protocol can never reach a deadlock before the agents are deployed.

Consider three (or more) agents A0, A1, A2 processing concurrently a large dataset split into three partitions arranged as a ring and neighboring each other: P0, P1, P2 (where P2 also neighbors P0). Each partition has one lock, that is held by only one agent at each timepoint. Imagine that agent Ai is responsible for merging data records that are next to each other between partition P0 and P1 (or P1 and P2, or P2 and P0). To execute the data merge, the agent needs to hold **both** locks at the same timepoint. Since the partitions are on a ring topology, each of the two locks is seen like "forks" that must be held together for the agent (philosopher) to eat with both hands (they are impolite abstract personas who use two forks, not a fork and a knife at the dining table). The problem here is how to assign (distribute or synchronize) N resources ("forks") shared by N adjacent agents (philosophers), where each agent process needs both its adjacent forks at once to proceed. The locks are the resource under dispute amongst agents. One might ask: where is the LLM in this example? The merge agents are LLM-based, and the lock-acquisition protocol they follow is proposed by an LLM coding agent as part of the pipeline code. The agent's runtime freedom is limited to when to attempt a merge. What NeSyOps checks is therefore the LLM-proposed protocol, not an individual runtime action. This is why, here, Stage 4 formalizes a system property that the proposed protocol must satisfy, the second use of Stage 4 defined above, rather than translating a single proposed action as in the airline case.

**Stage 1: Classify risk**. A single agent blocked on a lock delays one data merge. All three agents stalling simultaneously leads to a full pipeline execution stop, but no errors are indicated, nor is an exception raised because each individual agent is waiting for a lock, which is the expected behavior. This is precisely what makes deadlock hard to detect: there are no crashes, but the three processes (run by agents) wait forever. This is a high severity risk with low observability. So, it is better to formally verify the property before deployment rather than relying on runtime monitoring to identify it after it happens.

**Stage 2: Encode rules**. The model is composed of three agents, the three mutually exclusive locks (resources), specified formally in a language like TLA+, so that a model checker can process it. Each lock has a variable that tracks which agent is holding it. Each agent has a variable that tracks whether it is idle, holding one or holding two resources. The ring topology specification identifies the agents' position relative to its neighbors in the ring. The state transitions follow the protocol: get the left lock if free, then the right one if free, merge, then release both and return to idle. No order is fixed among agents; this way, Stage 5 (Verify) can check every possible ordering of the agents' steps, not just the step a single test run happens to produce.

Each agent runs independently and has no visibility into the state of its neighbors: the local information assumption that characterizes the Dining Philosophers problem. The protocol under test is the initial one (acquire left, then right), not the corrected version arrived at in Stage 6.

**Stage 3: Scope the model**. No agent may acquire a lock under an ordering that has not been verified in Stage 5. Agents remain free to choose when to attempt a merge, since timing alone cannot deadlock the pipeline. The acquisition order is fixed by the verified protocol, not decided by the agent at runtime.

**Stage 4: Formalize the property**. The property to check is "always in the future, no deadlock" (or, in a temporal logic: "AG ¬Deadlock"). This is interpreted as: in every state reachable from the initial one, along all possible branches of future runs, it is never the case that all three agents simultaneously hold one lock each, while blocked waiting for the other lock. Stage 5 will check this statement against the model specified in Stage 2.

**Stage 5: Verify**. A model checker exhaustively explores every reachable state, storing states it has already visited so that no state is explored twice. The model checker returns a counterexample stating that every agent has acquired its left lock and is thus blocked waiting for the right lock, which in turn is already held, as the left lock, by its neighbor, i.e.: A0 waits on A1, who waits on A2, who waits on A0. All three agents are stuck, and none can act from this state of affairs.

**Stage 6 (with return to stages 2 and 5). Revise, re-verify, then deploy and monitor.** The counterexample sends the protocol back to Stage 2 for revision. The fix targets circular wait. An order is set on the three partitions, and every agent is required to acquire its lower-numbered lock first, regardless of whether it is to the left or to the right under the original protocol. For two agents, this matches their original left-to-right order, but for the third agent it does not, and this breaks the cycle. This is a resource-hierarchy solution that changes the order of lock acquisition. Running Stage 5 against the reordered protocol, the model checker returns a proof that the all-blocked state is not reachable anymore. The system is monitored for cases Stage 2 did not anticipate and Stage 2 is updated whenever a new case falls outside what the rules cover.

## 4.2 Limitations and Open Problems

The six-stage workflow above simplifies the design and development of (agentic) AI systems step-by-step. Deploying AI in industry of course demands a full development lifecycle in which neurosymbolic verification becomes standard practice, not a stage that occasionally can be deployed before shipping.

As regards **limitations** of the proposed approach, one can identify at least three, all of which are **open research problems**. First, in Stage 4 the translation from natural language into a formal statement is usually LLM-assisted. Then, Stage 5 is only as good as that translation, especially if that translation itself is not verified. This demands human expert review or an independent check. Practical mitigations include generating several independent formalizations and checking them for equivalence and back translating the formal statement into natural language for review. Second, a solver's guarantee only covers the state space that Stage 2 (via rules) describes. In complex domains, full formalization is equally complex. Trade-offs then must be made: what to formalize? In industry, regulations sometimes demand that certain system features are guaranteed. Risk management frameworks (or laws, like the EU AI regulations) sometimes specify what policies are imposed externally; those, of course, must be rigorously implemented by the system under development. Third, formalization has a cost that must be weighed against risk, and there is no principled way to make that trade-off. Recent incidents of LLM-based agent misbehavior underline the absence of general principles for agent regulation [33].

# 5. The RAIL Framework Under NeSyOps: Reasoning, Assurances, Interfacing, and Learning

The four RAIL principles of neurosymbolic AI [24] map onto the NeSyOps methodological framework across the agentic AI (software) development lifecycle. Each RAIL principle is defined over a qualitative spectrum. Intermediate positions in this spectrum show different combinations of neural-based learning and formal logic approaches. To show how one positions a system under RAIL, consider the **reasoning dimension of an agentic AI system** that can be positioned in a point ranging from close to the pattern-matching end or close to the formal logical reasoning end of the **reasoning spectrum**. Here is where the six-stage NeSyOps sits on each of these four dimensions.

**The Reasoning principle** concerns the rigor of the AI system inference outputs. Stages 2 and 4 determine whether the system's reasoning outputs come from formal, formally verifiable inference, or from pattern-matching against similar examples the system was trained on. Stage 4 is what moves the workflow toward the formal end of the spectrum: it takes the agent's natural language proposal and translates it into a formal system. Without this translation, the agentic AI output is closer to ReAct-style pattern-matching [19, 20]. By computing the translation, the output can be reasoned about on a solver.

The Assurances dimension identifies if the system provides a guarantee or just evidence that it probably works. Stage 5 implements this. Instead of an offline test score or a canary release that tells that the system worked on test cases, a solver returns either a proof or a counterexample, covering every case the rules describe.

The Interfacing principle concerns whether a human outside the system can change how it behaves without changing the model. Stages 2 and 3 manage this: the rule file is kept separate from the agent itself, and the scope of the autonomous action is set outside the model. A domain expert can edit a rule in Stage 2 (for instance the refund limit) and the system remains working. This is akin to adding a new lemma to AlphaProof without needing to retrain it.

The Learning principle asks if the system improves in time and how. Stage 6 is where this happens, but with no retraining. When a runtime case arises that Stage 2 rules did not anticipate, it gets flagged and the rule file itself is edited to cover it. The system's knowledge grows because a person updates the rules, not because the neural networks’ weights are changed. This places NeSyOps, as introduced here, toward the weaker end of RAIL's learning dimension. Early neurosymbolic agents point to the complementary direction, in which symbolic knowledge guides neural learning [16, 17]; combining rule-guided learning with rule verification is a natural step for NeSyOps. Figure 2, adapted from the paper [24], illustrates the RAIL principles.

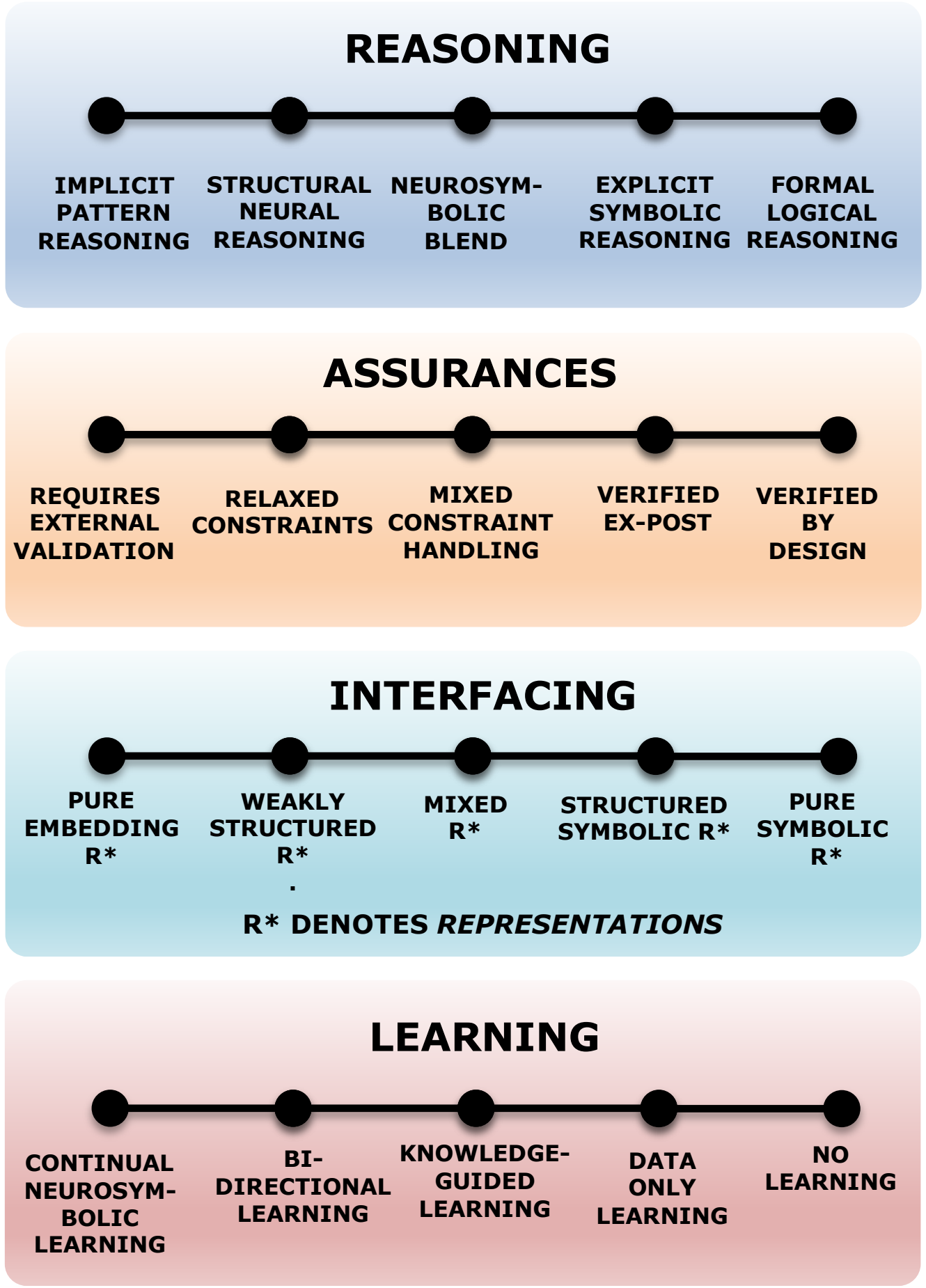

Figure 2: The RAIL Principles of Neurosymbolic AI. Adapted from source [24]. Each RAIL principle is represented over a qualitative spectrum, ranging from discrete, symbolic, fully interpretable to continuous, sub-symbolic (neural) and uninterpretable. Reference [24] exemplifies in detail how the RAIL principles contribute to improving the design of a full spectrum of (neurosymbolic) AI systems.

## 6. A Note on Agent World Models

Kahneman's System 1/System 2 framing described above applies not only to the modeling of a single agent's individual actions, but to the internal model the agent applies to anticipate these actions' consequences. Most agentic LLM-based AI systems today plan with a purely learned neural (or autoregressive) world model, and nothing guarantees that its predictions are correct [20, 34]. The selective use of System 2 applies here too: checking every predicted state against formal rules would be costly, so Stage 1 again decides which predictions require the check: those that lead to severe or irreversible actions.

The Joint Embedding Predictive Architecture (JEPA) is an effort to build world models toward richer AI [35]. LeCun has argued against autoregressive and other generative models as a basis for world models, proposing instead non-generative architectures that predict in an abstract representation space [36]. However, these abstract representations remain fully neural, and it is not yet clear that they recover real-world *structure* under small perturbations, i.e., small input changes in what the system has seen before still make the system unreliable. Neurosymbolic AI proposes structuring the world model itself [5, 6, 34]. Relational, typed, spatial, or logic-based structural representations allow one to check the predicted state of the world against the Stage 2 rule-like representations before any action is taken, not merely sampled. AlphaProof/AlphaGeometry [27, 28] do this for proof search, which is why they are placed at the strong end of RAIL's assurance dimension. Extending this idea to open-ended agentic domains (or agentic models of the world) remains one promising research direction to close the gap between agentic flexibility (or neural network flexibility) and the symbolic constraints that one needs to properly develop and deploy such models in relevant applications.

## 7. Conclusions

As mentioned above, LLM-based Agentic AI systems run on a probability distribution over tokens, not necessarily fixed code. MLOps, LLMOps, and AgentOps have to be adapted to test and monitor these systems' behavior toward real, safe industrial application of agentic systems. However, these methodologies currently do not include a (neurosymbolic) verification step. Such omission can lead to technical debt with consequences for the lifetime of future AI-based software systems engineering.

In this paper, I contributed a staged workflow that adds a verification stage to AgentOps, and analogously, can also be deployed into LLMOps and MLOps. The examples I provided above and the current use of automated reasoning combined with deep learning (or LLMs in general) in industrial scenarios, show that neurosymbolic AI is transitioning from a research field with low technology readiness levels (characteristic of academic research) into deployable industrial technologies [1, 2, 24].

However, as it is known from industrial practice and requirements of heavily regulated, safety-critical domains, only rigorous techniques can guarantee that AI systems running in these domains will satisfy their specified safety properties. Industry standards, competition, and legal requirements are sometimes translated into "five nines," 99.999% availability, widely used in, e.g., telecommunications to assure customers of negligible downtime. One can also mention the standards required in the aviation industry such as DO-178C [37], which assigns Design Assurance Level A to software whose failure could contribute to catastrophic failure conditions; certification guidance (AC 25.1309)[11] requires such conditions to be extremely improbable, on the order of $10^{-9}$ per flight-hour.

In conclusion, the fast transition of AI research into industry practice, although highly expected and widely reported in the media [2, 33], will demand assurances from AI engineers and vendors. Such assurances, however, have a clear cost that demands professional knowledge that goes beyond a particular technique; rather, they demand a comprehensive understanding of how logic, formal methods, and neurosymbolic techniques [4, 5, 9, 10] can complement the code generation and synthesis capabilities of agentic, generative AI tools. Ultimately, beyond the high expectations that current AI researchers envision, in particular in large research labs, industrial reality demands, for legal and economic reasons, guarantees that purely GenAI-based agentic systems cannot provide. It is in the domain of neurosymbolic AI that such logical and formal guarantees are harmonized with the efficiency of neural learning systems.

### Dedication

This article is dedicated to the great, late Daniel Kahneman. Having read his book before meeting him in person, I remember one of his remarks on the popularity of *Thinking, Fast and Slow* among AI researchers; he remarked, in essence, that he hoped readers would get past the first hundred pages.

I met Danny four times in my life. At AAAI-2020, just before the pandemic, I was lucky enough to listen to his insightful remarks in a fireside conversation organized by Francesca Rossi, alongside Turing Award laureates

[11] FAA Advisory Circular AC 25.1309-1A, System Design and Analysis.

Yoshua Bengio, Geoff Hinton, and Yann LeCun - a conversation that shaped much of the current AI research agenda, as reported in [5]. Danny was, as usual, brilliant, patiently explaining to a wide audience how his lifetime of research could help us better understand the reasoning abilities AI systems may enjoy sometime in the future.

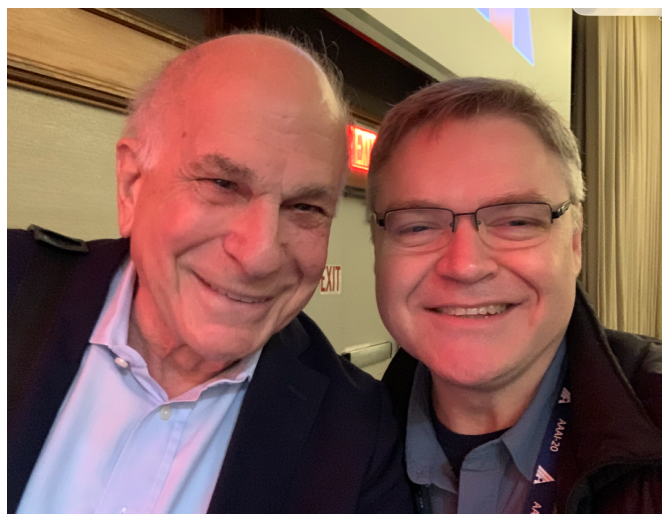

Figure 3: Daniel Kahneman and me at AAAI-2020.